\documentclass[conference]{IEEEtran}
\IEEEoverridecommandlockouts
\usepackage{cite}
\usepackage{amsmath,amssymb,amsfonts}
\usepackage{algorithmic}
\usepackage{graphicx}
\usepackage{textcomp}
\usepackage{xcolor}
\usepackage{booktabs}
\usepackage{multirow}
\usepackage{jabbrv}
\def\BibTeX{{\rm B\kern-.05em{\sc i\kern-.025em b}\kern-.08em
    T\kern-.1667em\lower.7ex\hbox{E}\kern-.125emX}}
\begin{document}
\bstctlcite{bstcontrol}

\title{Few-Shot Cross-Subject Intracortical Speech Decoding Using the Shared Response Model

\thanks{This work was partly supported by the Institute of Information \& Communications Technology Planning \& Evaluation (IITP) grant funded by the Korea government (MSIT) (No. RS-2019-II190079, Artificial Intelligence Graduate School Program (Korea University)) and the National Research Foundation of Korea (NRF) grant funded by the Korea government (MSIT) (No. RS-2026-25608054, Development of Agentic Brain-To-Speech Technology Based on a Neural Foundation Model).}}

\author{\IEEEauthorblockN{Ji-Hoon Heo}
\IEEEauthorblockA{\textit{Dept. of Artificial Intelligence} \\
\textit{Korea University}\\
Seoul, Republic of Korea \\
jihoon\_heo@korea.ac.kr}
\and
\IEEEauthorblockN{Jun-Young Kim}
\IEEEauthorblockA{\textit{Dept. of Artificial Intelligence}\\
\textit{Korea University}\\
Seoul, Republic of Korea \\
j\_y\_kim@korea.ac.kr}
\and
\IEEEauthorblockN{Seo-Hyun Lee}
\IEEEauthorblockA{\textit{Dept. of Artificial Intelligence}\\
\textit{Korea University}\\
Seoul, Republic of Korea \\
seohyunlee@korea.ac.kr}
}

\maketitle

\begin{abstract}
Recent advances in invasive speech brain–computer interfaces (BCIs) have demonstrated promising speech decoding performance. However, most existing approaches remain subject-dependent, requiring substantial amounts of neural data from each new user. In this study, we propose a shared response model (SRM)-based few-shot cross-subject adaptation framework that extracts shared neural representations from attempted and inner speech without requiring precise temporal correspondence across subjects. Using intracortical recordings from four participants performing attempted and inner speech tasks involving the same seven words, we construct a shared latent space from three source subjects and align neural responses from a held-out subject using limited target calibration data. A subject-specific decoder is then trained on the aligned neural features under a leave-one-subject-out evaluation setting. Experimental results show that SRM achieved the highest mean accuracy of 41.05~\% with target-only calibration, compared with 39.46~\% for the second-best method, principal component analysis (PCA). When source data were incorporated, SRM achieved the highest mean accuracy of 42.51~\%, compared with 35.60~\% for the second-best method, PCA followed by hyperalignment. These findings suggest that SRM-based alignment may improve word decoding performance with limited target calibration data, although the benefits of incorporating source-subject data remain modest and require further validation.
\end{abstract}


\section{INTRODUCTION}

Recent advances in artificial intelligence and deep learning have improved generalization across a range of fields.
In computer vision, domain generalization methods aim to maintain performance across environments and data distributions, a practical requirement for applications such as gesture recognition in human--robot interaction~\cite{lee2006gesture,zhou2022domain}.
In speech technology, generalization to speakers unseen during training has been studied in speaker-independent speech recognition and text-to-speech synthesis~\cite{lee2022hierspeech,lee2025hierspeechpp, meng2018speaker}.
In voice conversion, the same challenge arises when rendering an utterance in an unseen speaker's voice while preserving its linguistic content~\cite{choi2023diffhiervc,choi2024dddmvc}.

However, in BCIs that decode users' intentions from neural signals, individual differences in neural activity can substantially reduce performance when models trained on data from existing users are applied to new users, making cross-subject generalization a major research challenge~\cite{saha2020variability,jeong2022competition,ahn2023multiscale}. This challenge is particularly relevant to speech BCIs, which aim to restore communication for people with severe motor or speech impairments by decoding intended speech from neural signals associated with speech production~\cite{willett2023high,lee2021decoding,lee2023voicereconstruction}. These systems can convert phoneme sequences predicted by the neural decoder into text or synthesize speech waveforms from acoustic features derived from the decoder output~\cite{metzger2023high,kim2021fregan}. Although high decoding accuracy and shorter calibration times have been reported in recent invasive speech BCI studies, training a decoder for a new user still requires neural data collected from that user~\cite{card2024accurate}. Using neural data from existing participants to achieve effective speech decoding with limited calibration data from a new user is therefore an important direction toward practical speech BCIs.

To address this challenge, recent studies have used low-dimensional latent representations shared across participants to improve decoding performance for new individuals. Spalding et al. applied principal component analysis (PCA) to extract low-dimensional representations from participant-specific neural signals, then aligned these representations across participants using canonical correlation analysis to improve speech decoding performance~\cite{spalding2026shared}. However, because participant-specific PCA reduces dimensionality based on the variance within each participant's data without directly considering shared structure across participants, useful information may be lost during dimensionality reduction.

The shared response model (SRM) offers an alternative approach that jointly reduces features to a common dimensionality and aligns neural representations across participants using corresponding observations~\cite{chen2015reduced}. Bhattacharjee et al. used SRM to align participant-specific neural representations in a shared latent space and improve neural encoding performance, and Heo et al. used aligned latent representations to demonstrate the feasibility of cross-subject semantic decoding~\cite{bhattacharjee2026aligning,heo2026cross}. These prior SRM studies used speech perception data in which participants listened to the same audio stimulus, allowing neural responses to be aligned at corresponding time points in the stimulus. In attempted and inner speech, however, speech onset is not always directly observable, making it difficult to establish precise temporal correspondence across participants. Whether SRM can be applied to speech decoding without the precise temporal alignment used in these prior studies remains insufficiently explored.

We therefore propose an SRM-based framework for cross-subject intracortical speech decoding across conditions in which precise speech timing is difficult to determine. We learn a shared latent space from source participants' data using word--speech mode combinations as corresponding conditions across attempted and inner speech. We then use a small amount of calibration data to align the target participant's neural representations to this space. We train the classifier either on target calibration data alone or on the same calibration data supplemented with source data projected into the shared space. This comparison allows us to evaluate whether shared representations learned without precise temporal correspondence across participants are useful for decoding speech in a new participant and whether adding source data further improves decoding performance with the same target calibration data.

\begin{figure}[t]
    \centering
    \includegraphics[width=\columnwidth]{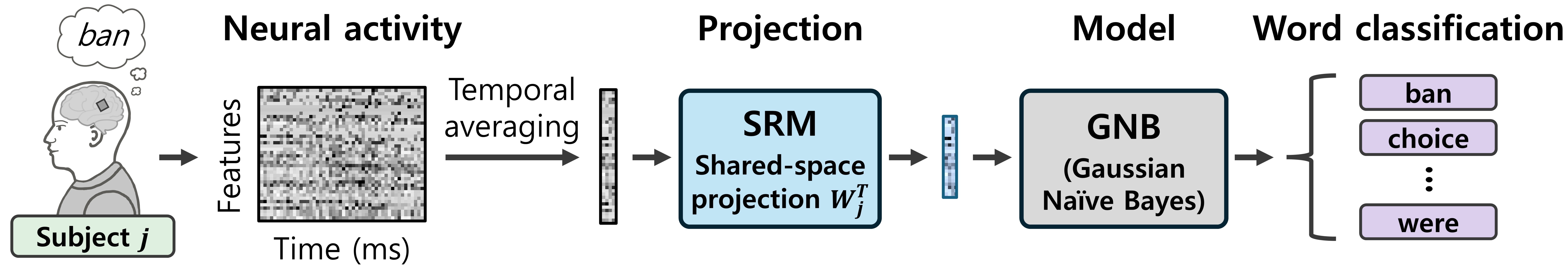}
    \caption{Seven-word decoding pipeline for target subject $j$. Trial-level features obtained by temporal averaging are projected into the SRM-derived shared space and classified using GNB.}
    \label{fig:overview}
\end{figure}

\section{METHODS}

\subsection{SRM-based Neural Signal Alignment}

We follow the SRM optimization framework described in~\cite{heo2026cross}. In this study, corresponding observations for alignment are constructed from condition-averaged neural responses for each word--mode combination.

For subject $i$, neural data are represented as $\mathbf{X}_i \in \mathbb{R}^{E_i \times N_i \times T}$, where $E_i$ and $N_i$ denote the subject-specific neural feature dimension and number of trials, respectively, and $T$ denotes the number of temporal samples. Neural activity is averaged over time to obtain trial-level feature vectors $\bar{\mathbf{X}}_i \in \mathbb{R}^{E_i \times N_i}$. These features are then averaged across trials for each word--mode combination to obtain condition-specific representations, which are arranged as columns of a condition matrix $\mathbf{F}_i \in \mathbb{R}^{E_i \times mc}$. Here, $m$ and $c$ denote the numbers of speech modes and word classes, respectively. In this study, we used five speech modes and seven word classes, giving $m=5$ and $c=7$. The columns are arranged in the same order across subjects so that each column corresponds to the same word--mode combination.

Using the condition matrices from source subjects, SRM estimates subject-specific projection matrices $\mathbf{W}_i \in \mathbb{R}^{E_i \times k}$ and a shared neural representation $\mathbf{S} \in \mathbb{R}^{k \times mc}$ that captures the common structure of condition-level responses. Here, $k$ denotes the shared latent dimension. Since neural features are represented as column vectors, $\mathbf{W}_i^\top \in \mathbb{R}^{k \times E_i}$ is applied to project each subject's $E_i$-dimensional features into the $k$-dimensional shared space. We set $k=10$ for all experiments based on preliminary experiments showing that SRM decoding performance plateaued at this dimensionality.

For a target subject $j$ excluded from source training, the target condition matrix $\mathbf{F}_j$ is constructed from calibration trials. In this study, we use 140 calibration trials, with four trials per word--mode combination. Following Heo et al., we estimate the target-specific projection matrix $\mathbf{W}_j$ to align the target condition representations with the shared representation $\mathbf{S}$ while keeping $\mathbf{S}$ fixed~\cite{heo2026cross}. Trial-level neural features are then projected into the shared space as
\begin{equation}
\mathbf{Z}_j = \mathbf{W}_j^\top \bar{\mathbf{X}}_j
\in \mathbb{R}^{k \times N_j}.
\label{eq:projection}
\end{equation}

Only calibration data are used to estimate the target-specific projection matrix. Test data are excluded from alignment fitting and projected into the shared space using the estimated matrix during evaluation.

\subsection{Shared-Space Decoder Training}

We use a Gaussian naive Bayes (GNB) classifier to evaluate the discriminability of aligned neural representations for seven-word classification, following Kunz et al.~\cite{kunz2025inner}. Trials from all five speech modes are pooled to train a single classifier, with class labels determined solely by the target word. Figure~\ref{fig:overview} illustrates the decoding pipeline for target subject $j$. Neural activity is averaged within each trial and projected into the source-derived shared space using $\mathbf{W}_j^\top$, estimated from target calibration data. The resulting low-dimensional features are classified into one of seven word classes using GNB.

Since source and target neural features are projected into the same shared latent space, source-subject data can also be used for classifier training. We therefore compare two training strategies. \textit{Calibration only} trains the classifier using only target calibration data, whereas \textit{Source + calibration} combines the same calibration data with all available source-subject trials projected into the shared space. Both strategies are evaluated on the same test set, which is excluded from classifier training. This comparison allows us to assess the effectiveness of shared neural representations and the contribution of additional source-subject data to decoding performance under limited target-data conditions.

\begin{table*}[t]
\centering
\caption{Cross-subject seven-word decoding accuracy (\%) under two classifier training settings.}
\label{tab:main}
\small
\setlength{\tabcolsep}{6pt}
\renewcommand{\arraystretch}{1.4}

\begin{tabular}{lcccc|ccc}
\hline
& \multicolumn{4}{c|}{Calibration only}
& \multicolumn{3}{c}{Source + calibration} \\
\cline{2-5} \cline{6-8}
Subject & SRM & PCA+HA & PCA & Raw calibration
& SRM & PCA+HA & PCA \\
\hline

T12
& $\mathbf{40.03 \pm 5.99}$
& $\underline{38.56 \pm 6.46}$
& $37.10 \pm 7.01$
& $35.25 \pm 4.98$
& $\mathbf{40.60 \pm 4.49}$
& $\underline{33.23 \pm 3.68}$
& $16.89 \pm 4.91$ \\

T15
& $\mathbf{38.57 \pm 6.31}$
& $32.20 \pm 4.81$
& $\underline{36.92 \pm 4.67}$
& $29.12 \pm 3.92$
& $\mathbf{41.65 \pm 6.70}$
& $\underline{32.86 \pm 3.34}$
& $18.79 \pm 4.87$ \\

T16
& $\underline{51.02 \pm 5.18}$
& $49.80 \pm 6.54$
& $50.82 \pm 6.04$
& $\mathbf{54.29 \pm 2.19}$
& $\mathbf{54.49 \pm 6.01}$
& $\underline{46.33 \pm 5.19}$
& $17.76 \pm 10.27$ \\

T17
& $\mathbf{34.57 \pm 6.59}$
& $\underline{33.14 \pm 5.34}$
& $33.00 \pm 4.59$
& $\mathbf{34.57 \pm 8.16}$
& $\mathbf{33.29 \pm 5.80}$
& $\underline{30.00 \pm 5.04}$
& $17.14 \pm 6.93$ \\

\hline
Mean
& $\mathbf{41.05 \pm 1.71}$
& $38.43 \pm 2.48$
& $\underline{39.46 \pm 2.89}$
& $38.31 \pm 2.55$
& $\mathbf{42.51 \pm 3.09}$
& $\underline{35.60 \pm 1.80}$
& $17.64 \pm 4.12$ \\
\hline
\end{tabular}

\vspace{4pt}
\parbox{\textwidth}{
\footnotesize
\textit{Note:} Values are reported as mean $\pm$ standard deviation across 10 test folds. The Mean row averages the four subjects, with standard deviation calculated from fold-wise subject averages. Bold and underlined values indicate the highest and second-highest accuracies, respectively.
}
\vspace{-12pt}
\end{table*}

\section{EXPERIMENTS}

\subsection{Dataset Description}

We used a publicly available intracortical neural recording dataset from Kunz et al.~\cite{kunz2025inner}. Neural recordings were obtained from four participants (T12, T15, T16, and T17) with speech impairments. During the experiments, participants were instructed to attempt or imagine seven English words. We used recordings from five speech conditions, including attempted vocalized speech, attempted mimed speech, and three inner speech conditions (motoric, first-person auditory, and third-person auditory). Following Kunz et al., we retained only electrode arrays with above-chance word decoding performance, resulting in different numbers of arrays across participants~\cite{kunz2025inner}. Neural feature vectors were constructed by combining threshold-crossing rates and spike-band power from the selected electrodes. 
Neural features were standardized using feature-wise z-score normalization separately for each subject. For source subjects, normalization statistics were computed from all available data. For the held-out target subject, the mean and standard deviation were estimated from calibration trials within each cross-validation fold and applied to the corresponding test trials.

\subsection{Experimental Setup}

We evaluated cross-subject neural alignment and decoding performance under a few-shot calibration setting. Among the four participants, three were designated as source subjects and the remaining participant as the target subject. This procedure was repeated until each participant had served as the target. We applied 10-fold cross-validation to the target data, stratified by word and speech mode to maintain balanced condition counts across folds. In each fold, one subset was reserved for testing, and four calibration trials per word--mode combination were randomly selected from the remaining nine folds, resulting in 140 calibration trials. The selected trials were averaged within each condition to obtain corresponding neural representations for alignment. Neural features were extracted from a fixed 0--500 ms window relative to the Go cue.

We compared SRM with PCA and PCA followed by hyperalignment (HA), denoted as PCA+HA~\cite{haxby2011common}. PCA was applied independently to each subject without cross-subject alignment. For PCA+HA, subject-specific neural features were first reduced to $k$ dimensions using PCA, then aligned across subjects using corresponding word--mode representations. Both SRM and PCA+HA used all available source data to construct shared representations, while target alignment relied exclusively on calibration data. As an additional baseline, we evaluated a raw-feature classifier trained only on target calibration data without dimensionality reduction or alignment.

\subsection{Evaluation Metrics}

We evaluated decoding performance using classification accuracy (\%) across the seven words, with a chance-level accuracy of 14.29~\%. For each participant, accuracy was averaged across the 10 test folds, and overall performance was calculated by averaging the results across all four participants.

\section{RESULTS}

\subsection{Decoding Performance with Calibration Data Only}

Table~\ref{tab:main} presents the word classification accuracy across four participants. When the classifier was trained using only calibration data, SRM achieved the highest mean accuracy of 41.05~\%, outperforming PCA+HA (38.43~\%), PCA (39.46~\%), and Raw (38.31~\%). In particular, SRM improved accuracy over Raw by 4.78 and 9.45 percentage points for T12 and T15, respectively. In contrast, Raw achieved the highest accuracy for T16, while SRM and Raw both achieved a mean accuracy of 34.57~\% for T17. These results suggest that the shared latent space constructed by SRM can provide effective neural feature representations even with limited calibration data. However, the performance improvements of SRM were not consistent across all participants.

\subsection{Decoding Performance with Source and Calibration Data}

When both source and target calibration data were used for classifier training, SRM achieved the highest mean accuracy of 42.51~\%, outperforming PCA+HA (35.60~\%) and PCA (17.64~\%). Within this training setting, SRM achieved the highest mean accuracy among the compared methods for all four participants, with 40.60~\% for T12, 41.65~\% for T15, 54.49~\% for T16, and 33.29~\% for T17.

Compared with the calibration-only setting, incorporating source data increased the mean accuracy of SRM from 41.05~\% to 42.51~\%. In contrast, PCA+HA and PCA showed decreases in mean accuracy after incorporating source data. Taken together, these findings suggest that the shared space constructed by SRM may facilitate the utilization of neural data from existing participants. However, the improvement from incorporating source data was modest, and its statistical significance was not separately evaluated. Therefore, the observed benefit should be interpreted as preliminary.

\section{DISCUSSIONS}

\subsection{Shared Neural Representation Learning without Precise Time-Point Correspondence}

% Our results suggest that condition-averaged responses computed over a fixed time window can retain information useful for cross-subject alignment and word discrimination. We used SRM to identify structure shared across subjects in these responses. Even when the classifier was trained using only the target subject’s calibration data, SRM yielded higher mean classification accuracy than the original features. This finding suggests that the low-dimensional shared latent space learned by SRM may be useful for word discrimination in new subjects. Because we did not separately evaluate the contribution of temporal averaging to performance, future work should compare this approach with a method that identifies speech onsets for each word–mode combination and uses them to align neural responses.

We applied SRM, previously used to align neural responses across subjects during speech listening, to cross-subject word decoding in attempted and inner speech~\cite{bhattacharjee2026aligning, heo2026cross}. When the classifier was trained on the target-subject's calibration data alone, low-dimensional SRM features yielded higher mean classification accuracy than the unprojected time-averaged features. 
%This result suggests that SRM can learn shared representations that support word discrimination in new subjects without precise temporal alignment. 
These results suggest that SRM can learn shared representations that support word discrimination in new subjects without precise temporal alignment, as in prior studies that performed classification without matching individual time points across subjects~\cite{yu2019weighted,zhao2020diagnosis}. Future work should evaluate how alignment to estimated speech onsets and feature extraction that preserves the temporal structure of neural responses affect SRM-based decoding in new subjects.

\subsection{Potential of Source-Subject Data for Decoder Training}

% The effect of adding source data differed across alignment methods. With
% PCA, adding source data reduced accuracy to chance level, possibly because
% the latent spaces learned independently for each subject lacked
% correspondence. With PCA+HA, adding source data did not improve accuracy
% over training on target calibration data alone. The modest improvement
% with SRM suggests that a shared space learned from corresponding neural
% responses across multiple source subjects may help integrate word-related
% information across subjects~\cite{chen2015reduced}. In the present
% seven-word classification task, target calibration data alone may have
% provided much of the information needed for GNB classification. Future
% work should vary task difficulty, calibration set size, and decoder
% complexity to determine when source data can effectively supplement
% target calibration data through SRM.

The effect of adding source data to decoder training varied depending on the alignment method. With PCA, mean accuracy fell close to chance level, possibly due to the lack of correspondence between independently learned latent spaces. The slight decrease in accuracy with PCA+HA suggests that information loss during PCA may limit the effectiveness of subsequent alignment. In contrast, we observed a slight improvement in accuracy with SRM, suggesting that source data aligned to the shared space learned by SRM may also help distinguish words in the target subject. However, because the seven-word classification task was relatively simple, the target subject’s calibration data may already have contained much of the information needed for classification. Future work should evaluate how the effect of SRM-based cross-subject alignment varies with task difficulty, the amount of calibration data, and decoder complexity.

\section{CONCLUSION}

% In this study, we investigated an SRM-based few-shot adaptation approach to learning shared neural representations across subjects without precise temporal alignment, using neural recordings from multiple speech modes. Experiments involving four participants showed that SRM achieved the highest mean classification accuracy in both calibration-only and source-plus-calibration settings. In particular, incorporating source-subject data yielded a modest improvement in mean accuracy. Although the observed improvement was limited and its generalizability requires further validation, these findings suggest that SRM-based shared representation learning may help mitigate inter-subject variability and facilitate the effective utilization of existing subjects' neural data for cross-subject speech decoding. Future work will investigate whether shared neural representations provide greater benefits in more challenging speech decoding tasks and with more complex decoding models.

In this study, we examined an SRM-based few-shot adaptation method for effective cross-subject speech decoding. In experiments with four subjects, SRM achieved the highest mean classification accuracy both when the decoder was trained using only the target subject’s calibration data and when source data were also included in training. In particular, adding source-subject data slightly improved SRM’s mean accuracy, whereas accuracy declined with the other methods. These results suggest that using SRM may reduce the impact of variability across subjects and facilitate the use of neural data from existing subjects to decode speech in new subjects.

\bibliographystyle{jabbrv_IEEEtran}
\bibliography{references}

\end{document}